\documentclass[11pt]{article}

\usepackage{amsmath}
\usepackage{authblk}
\usepackage{graphicx}
\usepackage{enumerate}
\usepackage{natbib}
\usepackage{url} 
\usepackage[utf8]{inputenc}

\usepackage{amsmath}
\usepackage{amsthm}
\usepackage{multicol}
\usepackage{amssymb}
\usepackage{algpseudocode} 
\usepackage{algorithm}
\usepackage[mathcal]{euscript}
\usepackage[english]{babel}
\usepackage{adjustbox}
\usepackage[T1]{fontenc}
\usepackage{url}            
\usepackage{booktabs}       
\usepackage{amsfonts}       
\usepackage{nicefrac}       
\usepackage{microtype}      
\usepackage{tikz}
\usetikzlibrary{positioning}
\usepackage{graphicx}
\usepackage[nottoc,notlot,notlof]{tocbibind}
\usepackage{mathabx}
\usepackage[inline]{enumitem}
\usepackage{lmodern}
\usepackage{hyperref}

\usepackage{adjustbox}
\usepackage[english]{babel}
\usepackage[T1]{fontenc}
\usepackage{url}
\usepackage{multirow}
\usepackage{xcolor}
\usepackage{tikz}
\usepackage{graphicx}
\usepackage{caption}
\usepackage{subcaption}

\usepackage{caption}
\usetikzlibrary{positioning, fit}

\def\XB{\mathbb{X}}
\def\YB{\mathbb{Y}}

\def\Div{\mathsf{D}}

\renewcommand{\le}{\leqslant}
\renewcommand{\ge}{\geqslant}
\renewcommand{\to}{\rightarrow}

\newcommand{\EE}{{\mathbb{E}}}

\def\be#1\ee{\begin{equation}#1\end{equation}}

\newcommand{\R}{\mathbb R}
\newcommand{\N}{\mathbb N}

\def\be#1\ee{\begin{equation}#1\end{equation}}

\def\bqa{\begin{eqnarray}}
\def\eqa{\end{eqnarray}}

\newcommand{\bd}{\begin{displaymath}}
\newcommand{\ed}{\end{displaymath}}
\newcommand{\ba}{\begin{eqnarray}}
\newcommand{\ea}{\end{eqnarray}}

\def\N{\mathbb{N}}
\def\R{\mathbb{R}}

\def \PP{\mathcal{P}}

\usepackage{hyperref}
\usepackage{booktabs}
\usepackage[inline]{enumitem}
\usepackage{verbatim}

\usepackage{caption}
\theoremstyle{plain}

\newtheorem{theorem}{Theorem}[section]

\newtheorem{proposition}[theorem]{Proposition}
\theoremstyle{remark}
\newtheorem{definition}[theorem]{Definition}

\newtheorem{remark}{Remark} 

\title{A mathematical framework to evaluate Artificial Intelligence in science}

\author[1]{Gennaro Auricchio}
\author[2]{Barbara Tarantino}
\author[2]{Paolo Giudici}
\author[3]{Giuseppe Toscani}

\affil[1]{Department of Mathematics, University of Padua,
via Trieste 36,
Padova, 35100 Italy}

\affil[2]{Department of Economics and Management, University of Pavia (Italy)}

\affil[3]{Department of Mathematics, University of Pavia, and IMATI CNR.
via Ferrata 1,
Pavia, 27100 Italy}

\affil[ ]{\texttt{gennaro.auricchio@unipd.it},
\texttt{barbara.tarantino@unipv.it},
\texttt{paolo.giudici@unipv.it},
\texttt{giuseppe.toscani@unipv.it}}
\date{}

\begin{document}

\maketitle

\begin{abstract}
Predictive accuracy is a standard criterion for evaluating artificial intelligence models in scientific applications.
    However, accurate predictions on observed data do not necessarily imply consistency with the scientific properties of the underlying phenomenon.
    We develop a mathematical framework for assessing the
    response of predictive probability laws to scientifically informed input transformations. The framework combines discrepancies between probability measures with prior information on transformations expected to preserve or alter the underlying phenomenon. We investigate the properties of these discrepancies and establish conditions under which observable changes in predictive distributions
    yield bounds on their deviation from the underlying
    conditional laws.
    We first apply the framework to Galton-board
    models, for which the probability law is known and has a closed form. 
    We then consider a biological  problem, which concerns interactions between drugs and proteins. Structural information about the protein region involved in drug binding is used to define sensitive and invariant transformations for evaluating three predictors.
    The results reveal differences in structural sensitivity that are not captured by conventional measures of predictive discrimination. In particular, the expected sensitivity ordering is observed in a model trained to mitigate target-related statistical bias, but not in the model achieving the highest predictive discrimination. These findings establish distributional auditing as a complementary approach to evaluating the behaviour of data driven  predictors under structurally informed transformations.
\end{abstract}

\textbf{Keywords:} Artificial Intelligence, Machine Learning, Interventional evaluation.

\section{Introduction}
\label{sec:intro}

Real-world problems are largely defined by the quantities that do not change under transformations.
For example, the motion of a ball rolling back and forth in a frictionless bowl does not depend on the time at which the experiment is performed.
Likewise, the motion of a planet orbiting the Sun does not change if the system is rotated by any angle about the Sun.
In both cases, the physical laws governing the observed phenomenon are indistinguishable before and after the transformation.
In physics, these invariances are formalized by Noether's theorem,\cite{noether1983invariante} a foundational result establishing a correspondence between the continuous symmetries of a physical system and its conserved quantities.
It is important to note, however, that such invariance does not hold under arbitrary changes to the experiment: if we increase the radius of the bowl the motion will change.
Similarly, altering the relative position of the Sun to the planet would modify the orbit.
More broadly, in any experiment, some modifications leave the outcome unchanged, while others alter it entirely.
Understanding which modifications are meaningful and which are not is central to understanding the laws describing the phenomenon.
Such symmetries are relevant when assessing whether an empirical model fully captures the nature of a phenomenon of interest.
Consider, for example, a neural network trained to predict a physical process such as the motion of a planet in a gravitational field.
In this setting, standard practice is to collect observations of planetary motion and partition them into a \textit{training set}, used to fit the parameters of the model, and a \textit{held-out test set}, used to assess how well the trained model generalizes to unseen data.
Notably, this procedure does not by itself verify whether the model respects the invariances that the phenomenon under study may possess.
However, this evaluation criterion, known as \textit{held-out predictive accuracy}, remains the dominant standard for assessing deep learning models in scientific machine learning, including biological applications, such as drug--target interaction (DTI) prediction and gene perturbation response prediction.\cite{wu2018moleculenet,huang2021therapeutics,lotfollahi2023predicting} 
In these settings, high predictive accuracy is often interpreted as evidence of scientifically meaningful behavior.
This interpretation is fragile, as predictive accuracy measures are affected by statistical regularities that are present in the collected data, and not necessarily by the invariance properties of the event generating the phenomenon under study.\cite{pearl2009causality}
This gap is central to modern machine learning, where high-capacity models can achieve strong accuracy performance by exploiting statistical evidence that does not necessarily align with the scientific structure of interest.\cite{geirhos2020shortcut,ilyas2019adversarial}
This limitation goes beyond physical applications. 
For example, high-performing
neural networks able to predict protein--ligand affinity have been shown to rely substantially on ligand memorisation rather than understanding how different amino acid sequences give different information of how a protein interacts with a specific drug.\cite{mastropietro2023learning}
Attaining a good precision on a held out test set taken from a standard benchmark can be the result of different forms of distributional biases,\cite{lin2025tapb,wallach2018ligand,graber2025resolving} leading the trained model to fail on structurally similar compounds with markedly different functional behaviour as it is unable to identify what is the relevant part of the input fed to it.\cite{vantilborg2022activity}
In other words, predictive accuracy can establish whether a model predicts well on a given distribution, but cannot guarantee that the model captured all the scientifically relevant structures that operate behind the experiment under consideration.
A principled response to this problem is to move from observational to interventional evaluation (IE). 
In IE the question is not only whether a model predicts correctly on a given dataset, but how its predictions change under controlled perturbations of the input determined by known structures of the phenomenon under study.
In other terms, IE allows one to establish whether a model is capable of generalizing predictions based on scientific reasoning and not only on the available data.\cite{pearl2009causality,peters2016causal} 
This perspective has informed several  lines of work, including causal abstraction of internal representations,\cite{geiger2021causal,geiger2024finding} model-randomisation tests for explanation faithfulness,\cite{adebayo2018sanity} and perturbation probes of reasoning behaviour in language models.\cite{xu2025reimagine,zhang2025llmscan} 
In predictions based on scientific reasoning, domain knowledge provides a structured way to perturb the possible inputs, enabling comparison of model responses, under relevant and  not relevant perturbations. 
This can yield a post-hoc audit, that can assess whether a model preserves the physical characteristics of the underlying phenomena.\cite{tarantino2026isaacauditingcausalreasoning}

\section{Mathematical Formulation of the problem}
\label{sec:framework}

In this section, we formalize the framework under which we will operate, recall the main concepts and introduce our new definitions. 
We denote by $\Theta$ a generic set of possible observable parameters and assume that $\Theta=\XB\times\YB$, where $\XB$ denotes the set of possible experiments while $\YB$ denotes the set of all possible outcomes.
Thus a couple $(x,y)\in\Theta$ describes an experiment $x\in\XB$ whose outcome is $y\in\YB$.
In what follows, given a set $\mathbb{A}$, $\PP(\mathbb A)$ denotes the set of probability distributions over $\mathbb A$.

\subsection{Discrepancy Functions}
We denote with $\PP(\YB)$ the set of probability measures over the space $\YB$ and assume to have access to a function $\Div:\PP(\YB)\times\PP(\YB)\to[0,\infty]$.
In what follows, we say that $\Div$ is a \emph{discrepancy function}\footnote{Within the machine learning field, such functions are also known as \textit{loss} or \textit{score} functions.\cite{gneiting2007probabilistic}} if it satisfies the following two conditions
\begin{enumerate}
    \item[(i)] \emph{Identity of indiscernibles:} for every $\mu,\nu\in\PP(\YB)$,
    \begin{equation*}
        \Div(\mu,\nu)=0 \quad\Longleftrightarrow\quad \mu=\nu.
    \end{equation*}
    A function $\Div$ satisfying this property is also said to be proper.
    \item[(ii)] \emph{Lower semicontinuity:} $\Div$ is lower semicontinuous with
    respect to the weak topology on $\PP(\YB)\times\PP(\YB)$, that is, for all
    sequences $\mu_n\rightharpoonup\mu$ and $\nu_n\rightharpoonup\nu$,
    \begin{equation*}
        \Div(\mu,\nu)\le \liminf_{n\to\infty} \Div(\mu_n,\nu_n).
    \end{equation*}
\end{enumerate}

The idea behind a discrepancy function is to measure how different two probability distributions $\nu,\nu^\prime\in\PP(\YB)$ are, a timeless problem that dates back to Kolmogorov\cite{kolmogoroff1931analytischen} and Smirnov\cite{smirnov1948table} and inspired a stream of discrepancies with different properties. 
Measuring the difference between two distributions is still relevant today, and assessing the differences between two probability measures is a key sub-problem in many fields of science and engineering,\cite{gibbs2002choosing,pmlr-v258-banerjee25a,qu2025gene,fiorucci2023optimal} in particular for machine learning.\cite{bellomo2026new,bellomo2026scientific} 
Further, the previous application of such discrepancies to problems arising in other fields, such as statistical physics, allows for a deep understanding of the importance of the various properties naturally linked to each of them.\cite{Auricchio2025MultivariateGini,auricchio2025kinetic,auricchio2026measure} 

Since not every discrepancy is a metric and only some of them can be estimated from data observations, it is useful to distinguish two additional properties.
\begin{enumerate}
    \item[(iii)] \emph{Triangle inequality:} for every $\mu,\nu,\rho\in\PP(\YB)$,
    \begin{equation*}
        \Div(\mu,\rho)\le \Div(\mu,\nu)+\Div(\nu,\rho).
    \end{equation*}
    Together with (i), and if in addition $\Div$ is symmetric, this makes $\Div$ a metric on $\PP(\YB)$.

    \item[(iv)] \emph{MonteCarlo consistency}: there exists a rate
$\alpha=\alpha(d)>0$, depending on the dimension $d$ of $\YB$
(and on $\Div$), such that for every $\mu\in\PP(\YB)$ there is a constant
$C_\mu<\infty$ (which may also depend on $d$) with the following property: if
$Y_1,\dots,Y_N$ are i.i.d.\ observations from $\mu$ and
$\hat\mu_N=\frac1N\sum_{i=1}^N\delta_{Y_i}$ is the empirical measure, then
for every $N\ge 1$
\begin{equation}\label{eq:mc-consistency}
    \mathbb{E}\big[\Div(\mu,\hat\mu_N)\big]\le \frac{C_\mu}{N^{\alpha(d)}} .
\end{equation}
In particular, the discrepancy between a (possibly continuous) distribution
and its empirical approximation vanishes as $N\to\infty$. 
\end{enumerate}

\begin{remark}
    If a symmetric discrepancy $\Div$ satisfies both the triangular inequality and the MonteCarlo consistency property, then it also satisfies a weaker version of the lower semicontinuity.
    Indeed, given two empirical distributions $\mu_n$ and $\nu_n$ sampled from $\mu$ and $\nu$, respectively, the triangular inequality gives
    \begin{equation}
        \Div(\mu,\nu) \le \Div(\mu,\mu_n) + \Div(\mu_n,\nu_n) + \Div(\nu_n,\nu),
    \end{equation}
    that is, $\Div(\mu,\nu) - \Div(\mu,\mu_n) - \Div(\nu_n,\nu) \le \Div(\mu_n,\nu_n)$.
    By MonteCarlo consistency, there exists a constant $C_{\mu,\nu}>0$ such that
    $\mathbb{E}\big[\Div(\mu,\mu_n) + \Div(\nu_n,\nu)\big] \le C_{\mu,\nu}\, n^{-\alpha(d)}$.
    If we take the expected values, we have
    \begin{equation}
    \label{eq:mctosc}
        \mathbb{E}\big[\Div(\mu,\nu)\big] - \frac{C_{\mu,\nu}}{n^{\alpha(d)}} \le \mathbb{E}\big[\Div(\mu_n,\nu_n)\big].
    \end{equation}
    Taking the $\liminf$ as $n\to\infty$ in \eqref{eq:mctosc} yields the following lower semicontinuity property
    \begin{equation}
        \Div(\mu,\nu) \le \liminf_{n\to\infty} \mathbb{E}\big[\Div(\mu_n,\nu_n)\big].
    \end{equation}
    \end{remark}
    We recall below some of the most common discrepancies used in machine learning, and comment on them. 
    Throughout, $X,X'\sim\mu$ and $Y,Y'\sim\nu$ denote independent random variables with same distribution, where $\mu\in\mathcal{P}(\mathcal{X})$ and $\nu\in\mathcal{P}(\mathcal{Y})$.

\begin{itemize}

    \item The \emph{$L^2$ distance}, defined as
    \[
    \|\mu-\nu\|_{L^2}=\Big(\int_{\YB}\big(p(y)-q(y)\big)^2\,\mathrm{d}\lambda(y)\Big)^{1/2},
    \]
    where $\lambda$ is a reference measure and $p=\frac{\mathrm{d}\mu}{\mathrm{d}\lambda}$, $q=\frac{\mathrm{d}\nu}{\mathrm{d}\lambda}$ are the densities of $\mu$ and $\nu$ with respect to $\lambda$.
    When $\mu$ and $\nu$ are supported on a common finite set $\{y_1,\dots,y_n\}\subseteq\YB$, taking $\lambda$ to be the counting measure yields the Euclidean distance between the weight vectors $\mu_i=\mu(\{y_i\})$ and $\nu_i=\nu(\{y_i\})$,
    \[
    \|\mu-\nu\|_{2}=\Big(\sum_{i=1}^n(\mu_i-\nu_i)^2\Big)^{1/2}
    \]
    also known as the (unnormalized) Mean Square Error.
    In both cases the quantity is a metric, but it is defined only for measures that are absolutely continuous with respect to a prescribed $\lambda$ (with square-integrable densities) or that share the same support. It is therefore not directly applicable to general empirical measures and thus it does not satisfy the MonteCarlo Consistency property.
    \item The \emph{Wasserstein distance},  defined as
    \[
    W_p(\mu,\nu)=\Big(\inf_{\gamma\in\Gamma(\mu,\nu)}\int_{\YB\times\YB} d(x,y)^p\,\mathrm{d}\gamma(x,y)\Big)^{1/p},
    \]
    for $p\ge1$, where $\Gamma(\mu,\nu)$ is the set of couplings and $\YB$ is a metric space with distance $d$, is a metric on the set of probability measures with finite $p$-th moment.
    This metric can be seen as a generalization of quantile based discrepancies such as the Pinball distance, used in transformer models.
    The Wasserstein Distance satisfies the MonteCarlo Consistency property, but the rate deteriorates with the dimension: for $\YB\subseteq\mathbb{R}^d$ one has, up to logarithmic factors, $\mathbb{E}\,[W_p(\mu_N,\mu)]\lesssim N^{-1/d}$ when $d>2p$.\cite{fournier2015rate}
    Distributional limit theorems are available in special cases (e.g., $d=1$ or finitely supported measures), but hypothesis testing is considerably more delicate than for the kernel-based quantities below.\cite{bobkov2019one}

 \item The \emph{Kullback--Leibler discrepancy}, defined as 
    $\mathrm{KL}(\mu\,\|\,\nu)=\int \log\!\big(\tfrac{\mathrm{d}\mu}{\mathrm{d}\nu}\big)\,\mathrm{d}\mu$
    if $\mu\ll\nu$ and $+\infty$ otherwise, acting as the continuous counterpart to the cross-entropy used in information science.\cite{langley1996elements}
    It is not symmetric, does not satisfy the triangle inequality, and takes values in $[0,\infty]$. 
    In particular, it attains unbounded value whenever comparing a discrete distribution and an absolutely continuous distribution, hence it does not satisfy \eqref{eq:mc-consistency}.

    \item The \emph{energy distance}, defined as
    \[
        \mathcal{E}(\mu,\nu)=2\,\mathbb{E}\|X-Y\|-\mathbb{E}\|X-X'\|-\mathbb{E}\|Y-Y'\|
    \]
    is non-negative and vanishes if and only if $\mu=\nu$. 
   A metric on the set of probability measures on $\mathbb{R}^d$ with finite first moment is obtained by taking its square root $\sqrt{\mathcal{E}}$.\cite{szekely2013energy}
    A direct computation gives $\mathbb{E}[\mathcal{E}(\mu_N,\mu)]=\frac1N\,\mathbb{E}\|X-X'\|$, hence $\mathbb{E}[\sqrt{\mathcal{E}}(\mu_N,\mu)]=\mathcal{O}(N^{-1/2})$ independently of the dimension, and permutation-based two-sample tests are available.
    It has been recently shown\cite{auricchio2025kinetic} that energy distances are equal to the Fourier Based Metrics\cite{carrillo2007contractive,auricchio2020equivalence} up to a multiplicative factor. For this reason, we will not consider the Fourier Based Metrics as separate discrepancies.
    Likewise, for one dimensional laws, the energy distance boils down to the Cramer-Von Mises distance, a well-known Gini-like discrepancy,\cite{bellemare2017cramer} hence we will not consider this Cramer-von Mises distance as a separate discrepancy. 
    \item The \emph{maximum mean discrepancy}, defined as
    \[
    \mathrm{MMD}(\mu,\nu)=\|m_\mu-m_\nu\|_{\mathcal H}=\sup_{\|f\|_{\mathcal H}\le 1}\Big|\int f\,\mathrm{d}\mu-\int f\,\mathrm{d}\nu\Big|,
    \]
    where $m_\mu=\int k(\cdot,x)\,\mathrm{d}\mu(x)$ is the kernel mean embedding of $\mu$ in the reproducing kernel Hilbert space $\mathcal H$ with kernel $k$, is an integral probability metric, a class that also includes the Kolmogorov--Smirnov distance, obtained by taking the indicators of half-lines $f=\mathbf 1_{(-\infty,t]}$ as test functions.
    It is a metric whenever $k$ is characteristic.\cite{Sriperumbudur2010}
    For a bounded kernel, $\sup_{x}k(x,x)\le K$, one has $\mathbb{E}[\mathrm{MMD}(\mu_N,\mu)]\le\sqrt{K/N}$, a dimension-free MonteCarlo rate, and both unbiased estimators and asymptotically valid tests are available.\cite{Gretton2012}
    The energy distance is in fact the squared MMD associated with the (conditionally positive definite) kernel $k(x,y)=-\|x-y\|$.
\end{itemize}
The properties discussed above are summarised in Table~\ref{tab:discrepancies}.
\begin{table}[h]
\centering
\caption{Properties of common discrepancies. MC denotes MonteCarlo consistency
\eqref{eq:mc-consistency} with respect to an absolutely continuous distribution. The symbol $*$ denotes that the property holds with some additional conditions.}
\label{tab:discrepancies}
\begin{tabular}{lcccc}
\toprule
 & Metric & Symmetric & MC consistent & Rate (MC) \\
\midrule
Kullback--Leibler & no & no & no & -- \\
$L^2$ & yes$*$ & yes & no & -- \\
Wasserstein $W_p$ & yes & yes & yes & $N^{-1/d}$ ($d>2p$) \\
Energy distance $\sqrt{\mathcal{E}}$ & yes & yes & yes & $N^{-1/2}$ \\
MMD (characteristic $k$) & yes & yes & yes & $N^{-1/2}$ \\
\bottomrule
\end{tabular}
\end{table}

We refer the reader to Ref. \cite{auricchio2025kinetic} for an overview of the physics properties that characterise discrepancy functions.

\subsection{Phenomena, Predictors and their Invariants}
\label{sec:ppati}
We define as a \textit{phenomenon} over $\Theta$ a relation that binds the possible experiments to the possible outcomes.
To keep the model as general as possible, we assume that every phenomenon can be described by a probability measure $\gamma\in\PP(\Theta)$.
Thus $\gamma$ describes how likely it is observe outcome $y\in\YB$ starting from experiment $x\in\XB$.
We assume that $\XB$ is a topological space while $\YB$ is a Polish space, which ensures that the conditional probability $\gamma_{|x}\in\PP(\YB)$ exists and it is well-defined.\cite{kallenberg1997foundations}
The conditional law $\gamma_{|x}$ represents the distribution of possible outcomes starting from experiment $x\in\XB$.
We then say that an experiment $x\in\XB$ is deterministic, if the only outcome possible starting from $x$ is a fixed $y\in\YB$, so that $\gamma_{|x}=\delta_y$, with $\delta_y$ being the Dirac delta centred in $y\in\YB$.
The phenomenon is deterministic if each experiment is deterministic.
The distribution $\gamma$ fully characterizes the phenomenon we are interested to explain and predict. 
\begin{definition}
    Given $\Theta=\XB\times\YB$, any function $f:\XB\to\PP(\YB)$ is said to be a predictor.
    Given a predictor $f$, we say that $\nu=f(x)$ is the prediction of $f$ over the experiment $x\in\XB$.
\end{definition}
Given an experiment $x$, to assess the quality of a predictor $f$ we need to tell how close the predicted outcome $f(x)$ and the  distribution $\gamma_{|x}$ are.
In practice, however, the amount of knowledge we have on $\gamma$ is limited, and it is provided by physical experiments.
Following the principle proposed by Noether,\cite{noether1983invariante} we present an approach to assess how well a distribution is learnt based not only on how well the predictor fits the experimental evidence, but also on how much it is able to reproduce the invariant laws behind the phenomenon. 
For this reason, we assume that $\gamma$ is estimable not only by means of data, but also by means of a set of transformations that leave the phenomenon changed or unchanged.
This enables us to test a predictor not only using points but also using \textit{equivalent orbits}, i.e., set of experiments whose outcomes are equivalent to those observed in the sampled data, or \textit{sensitive orbits}, i.e., set of experiments in which the outcome is different from those  observed in the sample.
We formally introduce these concepts in the next two definitions.

\begin{definition}
\label{def:invariant}
    A function $\phi:\XB\to\XB$ is said to be an invariant transformation of the phenomenon if 
    \begin{equation}
        \gamma_{|x}=\gamma_{|\phi(x)}\qquad\qquad \gamma^{\XB}-a.e.\; x\in\XB.
    \end{equation}
    Given $\varepsilon>0$ and a discrepancy $\Div$, we say that $\phi$ is $\varepsilon$-invariant if
    \begin{equation}
        \Div(\gamma_{|x},\gamma_{|\phi(x)})<\varepsilon \quad\quad\gamma^{\XB}-a.e.\; x\in\XB.
    \end{equation}
    Lastly, we say that $\phi$ is $\varepsilon$-invariant in expectation if
    \begin{equation}
        \EE_x[\Div(\gamma_{|x},\gamma_{|\phi(x)})]<\varepsilon,
    \end{equation}
    where $x$ is distributed according to the marginal law of $\gamma$ on $\XB$.
\end{definition}
\begin{remark}
    Notice that being invariant implies being $\varepsilon$-invariant, which implies being $\varepsilon$-invariant in expectation.
    Moreover, there always exists an invariant transformation: the identity function on $\XB$.
\end{remark}

To summarize, an invariant transformation is a function that maps an experiment to an experiment with the same or similar outcome up to a tolerance parameter $\varepsilon>0$.

On the other side of the spectrum, we say that a transformation is $\delta$-sensitive if $\phi$ sends each $x$ to an element that has an outcome distribution that is sufficiently different from that associated with $x$.

\begin{definition}
\label{def:sensitive}
    Let $\delta>0$ be a sensitivity parameter and $\Div$ a discrepancy.
    We say that $\varphi:\XB\to\XB$ is a $\delta$-sensitive transformation if 
    \begin{equation}
        \Div(\gamma_{|x},\gamma_{|\varphi(x)})>\delta \quad\quad\gamma^{\XB}-a.e.\; x\in\XB.
    \end{equation}
    Moreover, we say that $\varphi$ is $\delta$-sensitive in expectation if
    \begin{equation}
        \EE_x[\Div(\gamma_{|x},\gamma_{|\varphi(x)})]>\delta,
    \end{equation}
    where $x$ is distributed according to the marginal of $\gamma$ on $\XB$.
\end{definition}

\begin{remark}
    As per $\varepsilon$-invariant transformations, being $\delta$-sensitive implies that the transformation is also $\delta$-sensitive in expectation.
\end{remark}
In other words, invariant transformations preserve the outcome of experiments, while sensitive transformations change them sensibly.

\subsection{Auditing a Neural Network via Invariant and Sensitive transformation}

In this section, we introduce the Noether Auditing Methodology (NAM), which we base on the notion of $\varepsilon$-invariant and $\delta$-sensitive transformation.
The key idea behind NAM is to evaluate a black box predictor, such as a neural network, against a dataset, namely  $\mathcal{D}=\{(x_i,y_i)\}_{i\in[|\mathcal{D}|]}\subset\Theta$, and its possible transformation along a set of known $\varepsilon$-invariant transformations, namely $\Phi_I$, and its known $\delta$-sensitive transformations, namely $\Phi_S$, for fixed parameters  $\varepsilon,\delta>0$.
In what follows, we use $\phi$ and $\varphi$ for invariant and sensitive transformations, respectively.

The dataset $\mathcal{D}$ plays the role of empirical knowledge gathered over the phenomenon $\gamma$, meaning that each $(x_i,y_i)\in\mathcal{D}$ is such that $y_i$ is a realization of $\gamma_{|x_i}$.
The set of transformation $\Phi_I$ can then be considered as a way to extend the available dataset $\mathcal{D}$ by considering the additional points $(\phi(x_i),y_i)$ with $\phi\in\Phi_I$ and $x_i\in\mathcal{D}_\XB$, where $\mathcal{D}_\XB$ denotes the set containing only the first entries of the elements in $\mathcal{D}$.

\begin{definition}
    Let $f$ be a predictor and let $\mathcal{D}$ be a dataset.
    We say that $f$ is $\tau$-well trained over $\mathcal{D}$ if
    \begin{equation}
        \Div(f(x_i),\hat\gamma_{|x_i})\le \tau, \qquad\qquad\qquad \forall x_i\in\mathcal{D}_\XB
    \end{equation}
    where $\hat \gamma_{|x_i}$ is the empirical distribution built over the set of observations whose first component is equal to $x_i$.
    We say that $\mathcal{D}$ is $\lambda$-representative of $\gamma$ if
    \begin{equation}
        \Div(\hat\gamma_{|x_i},\gamma_{|x_i})\le \lambda,\qquad\qquad\qquad \forall x_i\in\mathcal{D}_\XB.
    \end{equation}
\end{definition}

\begin{definition}
\label{def:stableNoether}
    Given $\alpha\in(0,1)$, $\varepsilon>0$, a set of $\varepsilon$-invariant transformation $\Phi_I$, a discrepancy $\Div$, and a finite cardinality dataset $\mathcal{D}$, we say that a predictor $f:\XB\to\PP(\YB)$ is $(\alpha,\beta)$-Noether stable with respect to $\phi\in\Phi_I$ and $\mathcal{D}$ if
    \begin{equation}
        \big|\{ x_i\in\mathcal{D}_{\XB}\ :\ \max_{\phi\in\Phi_I}\Div(f(\phi(x_i)),\gamma_{|\phi(x_i)})\le \alpha\}\big|\ge \beta |\mathcal{D}|
    \end{equation}
    where $|\mathcal{D}|$ is the cardinality of the dataset $\mathcal{D}$.
    Similarly, given $\Phi_S$ a set of $\delta$ sensitive transformations, we say that $f$ is $(\sigma,\eta)$-Noether sensitive with respect to $\Phi_S$ and $\mathcal{D}$ if
    \begin{equation}
        \big|\{ x_i\in\mathcal{D}_\XB\ :\ \min_{\varphi\in\Phi_S}\Div(f(\varphi(x_i)),\gamma_{|x_i})\ge \sigma\}\big|\ge \eta |\mathcal{D}|.
    \end{equation}
\end{definition}

\begin{remark}
    In Definition \ref{def:stableNoether}, we have that $\beta$ and $\eta$ play the role of percentage of points in the dataset $\mathcal{D}$ for which the condition of being stable and sensitive holds.
    Thus, according to our definition, the larger the values of $\beta$ and $\eta$, the better the $f$ is able to capture the mechanics behind the phenomenon under study.

    The parameters $\alpha$ and $\sigma$ instead represent the value at which we are willing to accept that the difference between $f(x)$ and $\gamma_{|x}$ is negligible, so that we can functionally consider them to be the same, or large enough so that we can consider them different.
\end{remark}

\subsection{Why the discrepancy Properties Matter}
\label{sec:why_assumptions}

In this section, we discuss why selecting discrepancies which possess certain properties is relevant for a Noether Auditing Methodology.

\subsubsection{Being Null at Identity}
We first comment on the property that ensures $\mu=\nu$ if $D(\mu,\nu)=0$.
This property plays an essential role as it allows one to uniquely identify the right conditional distribution.
Consider for example a simple metric that compares distributions by taking the absolute value of the mean difference
\[
D_s(\mu,\nu)=\Big|\EE[\mu]-\EE[\nu]\Big|.
\]
Notice that $D_s$ satisfies the triangular inequality, but $D_s(\mu,\nu)=0$ does not imply $\mu=\nu$.
Indeed, consider the case in which $\gamma_{|x}=\frac{1}{2}\delta_{-1}+\frac{1}{2}\delta_1$ and $f(x)=\delta_{0}$, then $D_s(f(x),\gamma_{|x})=0$.
In this case, a deterministic predictor is considered correct to approximate a random outcome.

More in general, we have the following property.

\begin{proposition}
    Assume that $\Div$ is such that $\Div(\mu,\nu)=0$ if and only if $\mu=\nu$ and let $\gamma^{\XB}$ be the marginal of the phenomenon $\gamma$ over $\XB$.
    Then, given a predictor $f:\XB\to\PP(\YB)$, if $\Div(f(x),\gamma_{|x})=0$ almost everywhere with respect to $\gamma^{\XB}$ and $f$ is measurable, then $\gamma=\nu_x\otimes\gamma^{\XB}$ with $\nu_x=f(x)$.
\end{proposition}

\begin{proof}
By hypothesis $f$ is measurable and assume $\gamma$ disintegrates as
\[
    \gamma(A)=\int_{\XB}\gamma_{|x}(A_x)\,\mathrm{d}\gamma^{\XB}(x),
    \qquad A\subseteq\XB\times\YB \text{ Borel},
\]
with $A_x=\{y:(x,y)\in A\}$.
By assumption, $\Div(f(x),\gamma_{|x})=0$ for all $x$ outside a $\gamma^{\XB}$-null set $N$, hence $f(x)=\gamma_{|x}$ on $\XB\setminus N$.
Therefore, with $\nu_x=f(x)$,
\[
    \gamma(A)=\int_{\XB}\gamma_{|x}(A_x)\,\mathrm{d}\gamma^{\XB}(x)
    =\int_{\XB}\nu_x(A_x)\,\mathrm{d}\gamma^{\XB}(x)
    =(\nu_x\otimes\gamma^{\XB})(A),
\]
for every Borel $A$, i.e.\ $\gamma=\nu_x\otimes\gamma^{\XB}$.
\end{proof}

\subsubsection{The Triangular Inequality}

We then comment on the role of the triangular inequality.
Both notions of stability introduced in Definition \ref{def:stableNoether} rely on our ability of comparing a predictor $f$ against the real conditional distribution $\gamma_{|\phi(x)}$ and $\gamma_{|x}$.
In general, however, it is impossible to access the distributions $\gamma_{|x}$ and $\gamma_{|\phi(x)}$.
In this section, we show that if $\Div$ satisfies the triangular inequality we can overcome this issue by considering the following surrogate function
\begin{equation}
    \Div(f(\phi(x)),f(x))
\end{equation}
for every $x\in\XB$, which is always estimable, meaning that it can be reliably approximated or computed.

\begin{theorem}
\label{thm:simplification_eps_delta}
     Given a dataset $\mathcal{D}$ that is $\lambda$ representative, let $f:\XB\to\PP(\YB)$ be a $\tau$-trained predictor over $\mathcal{D}$, $\Phi_I$ a set of $\varepsilon$-invariant transformations, and $\Phi_S$ a set of $\delta$-sensitive transformations.
    Then, if $\Div$ is symmetric, given a dataset $\mathcal{D}$, we have that
    \begin{enumerate}[label=(\roman*)]
        \item if $f$ is such that
        \begin{equation}
            \Big|\{x_i\ : \ \max_{\phi\in\Phi_I}\Div(f(\phi(x_i)),f(x_i))\le\alpha^\prime\}\Big|\ge \beta |\mathcal D|,
        \end{equation}
        then $f$ is $(\alpha,\beta)$-Noether stable with $\alpha=\alpha^\prime+\tau+\lambda+\varepsilon$.
        \item if $f$ is well-trained over the whole set of experiments $\XB$, $\sigma'>2\tau+2\lambda$, and
      \[
        \Big|\{x_i:\ \min_{\varphi\in\Phi_S}\Div(f(\varphi(x_i)),f(x_i))\ge\sigma'\}\Big|\ge\eta|\mathcal D|,
      \]
      then $f$ is $(\sigma,\eta)$-Noether sensitive with $\sigma=\sigma'-2\tau-2\lambda$.
        %
        \end{enumerate}
\end{theorem}

\begin{proof}
    Let us first prove the statement on $\varepsilon$-invariant transformations.
    By applying the triangular inequality multiple times we get that for every $x\in\XB$ it holds
    \begin{align*}
        \Div(f(\phi(x)),\gamma_{|\phi(x)}) &\le \Div(f(\phi(x)),f(x))+\Div(f(x),\hat\gamma_{|x})+\Div(\hat\gamma_{|x},\gamma_{|x})+\Div(\gamma_{|x},\gamma_{|\phi(x)}),
    \end{align*}
    where $\hat\gamma_{|x}$ is the empirical distribution built from the observations in $\mathcal{D}$ for which the first coordinate is equal to $x\in\XB$.
    We then have that if $f$ is well-trained on $\mathcal{D}$ then $\Div(f(x),\hat\gamma_{|x})\le \tau$, while if $\phi$ is $\varepsilon$-invariant then $\Div(\gamma_{|x},\gamma_{|\phi(x)})\le \varepsilon$.
    Thus, if also $\Div(\hat\gamma_{|x},\gamma_{|x})\le \lambda$, then
    \begin{equation*}
        \Div(f(\phi(x)),\gamma_{|\phi(x)}) \le \Div(f(\phi(x)),f(x)) +\tau + \varepsilon + \lambda.
    \end{equation*}
    Therefore $f$ is $(\alpha,\beta)$-Noether stable  since
    \begin{equation}
        \{x_i\ : \ \max_{\phi\in\Phi_I}\Div(f(\phi(x_i)),f(x_i))\le\alpha^\prime\}\subseteq \{x_i\ : \ \max_{\phi\in\Phi_I}\Div(f(\phi(x_i)),\gamma_{|x_i})\le\alpha\},
    \end{equation}
    which concludes the first part of the proof.
    %

    Let us now consider the set of $\delta$-sensitive transformations, that is $\Phi_S$.
    Through a similar argument, we have that
    \begin{align*}
        \Div(f(\varphi(x)),f(x))&\le \Div(f(\varphi(x)),\hat\gamma_{|\varphi(x)}) + \Div(\hat\gamma_{|\varphi(x)},\gamma_{|\varphi(x)})\\
        &\quad +\Div(\gamma_{|\varphi(x)},\gamma_{|x}) + \Div(\gamma_{|x},\hat\gamma_{|x}) + \Div(\hat\gamma_{|x},f(x))\\
        &\le \Div(f(\varphi(x)),\gamma_{|\varphi(x)}) +\Div(\gamma_{|\varphi(x)},\gamma_{|x}) + 2\lambda +2\tau.
    \end{align*}
    Therefore, we have that if $\Div(f(\varphi(x)),f(x))\ge \sigma^\prime + 2 \lambda + 2 \tau$, then 
    \begin{equation}
        \Div(f(\varphi(x)),\gamma_{|x})\ge \sigma,
    \end{equation}
    which concludes the proof.
\end{proof}

Note that (ii) is only a sufficient condition: the observable surrogate
$\Div(f(\varphi(x_i)),f(x_i))$ is bounded below only up to the errors $\tau$ and $\lambda$,
so a small value of the surrogate does not imply that $f(\varphi(x_i))$ is close to $\gamma_{|x_i}$.
Conversely, a $\delta$-sensitive $\varphi$ yields a large $\Div(f(\varphi(x_i)),\gamma_{|x_i})$
only if $f$ is accurate on the transformed input, i.e.\ $\Div(f(\varphi(x_i)),\gamma_{|\varphi(x_i)})\le\alpha$ with $\alpha<\delta$.
%
Moreover, the theorem highlights the role that the triangular inequality plays in estimating the Noether based auditing quantities along with the importance of having a model that is well-trained on the available dataset $\mathcal{D}$ and having a dataset that is representative of the underlying distribution $\gamma$.

\subsubsection{The MonteCarlo Consistency}
As seen in Theorem \ref{thm:simplification_eps_delta}, being able to check a predictor $f$ without having access to the real distribution $\gamma$ relies on the fact that $f$ is $\tau$-well trained on $\mathcal{D}$ and that $\mathcal{D}$ is $\lambda$-representative of $\gamma$.
This implies being able to assess the difference between the empirical conditional distribution $\hat \gamma_{|x}$ and the real conditional distribution $\gamma_{|x}$, thus requiring again access to the real distribution.
While the $\tau$-training depends on the training procedure that generated $f$, the hypothesis on $\mathcal{D}$ cannot be easily checked as usually accessing $\gamma$ directly is impossible.

However, if $\Div$ is MonteCarlo Consistent, we can relate the parameter determining the representativeness of the distribution to the number of observations we have in our dataset, assuming that the considered observations are i.i.d., allowing us to relate the parameter $\lambda$ to a suitable power of the number of elements in $\mathcal{D}_\XB$.

\section{A physical application}

We now examine how the previous measures of discrepancy work on a classic problem, related to the well-known “Galton Board”,
 a physical device that visually demonstrates the Central Limit Theorem by turning hundreds of independent random bounces into a predictable bell curve.\cite{galton1877typical}
Indeed, as recently shown in Ref. \cite{auricchio2025generalized}, Galton board can be easily generalized to furnish an iterative construction of a large class of probability distributions with a methodology close to that used to build residual neural networks.\cite{MarkowichPortaro2026}
Hence, by looking at a simple example that exhibits strong analogies with basic problems of machine learning, one can draw conclusions on more important applications.

\subsection{The Galton Board}

A Galton board is a device consisting of several key elements: beads, pegs, a vertical board and collection bins.\cite{galton1877typical}
The beads are released from the top of the board and fall downwards, bouncing off the pegs. 
Each peg causes a bead to move either to the left or to the right, with each direction having equal probability.
The collection bins at the bottom catch the beads and show how frequently they land in each position.
If we assume that each interaction with a peg moves to the right or to the left the bead by one unit, then the law describing the one-step variation of the bead position is given by
\begin{align}
    \label{Galton-it}
     \begin{cases}
  z_{k+1} =  z_k + X_k, \\
  z_0 = x_0
  \end{cases}
\end{align}
where $X_k$ is a Bernoulli variable that takes value $+1$ or $-1$ with equal probability.
Consequently, the bead position at the end of the board when it starts at position $x_0$ is of the form
\begin{equation}
\label{eq:galton_equation}
    x_0+\sum_{i=1}^MX_i
\end{equation}
where $M$ is the number of peg rows.
In this case, it is obvious that changing the initial position $x_0$, the number of peg rows, or the probability of moving to the right and left during each collision with a peg row affects the distribution of beads at the bottom of the Galton board.
In a simplified form, this experiment can be framed within our working assumptions as follows: 
\begin{itemize}
    \item the set of possible experiments $\XB$ is the set containing all the triplets $(x_0,N,M)$, that is $\XB=\R\times\N\times\N$, where $x_0$ determines the initial position of the bead, $N$ is the total number of beads poured in the board, and $M$ the number of peg rows;
    \item The set of possible outcomes $\YB$ is the real line $\R$ and describes where the bead will be located after interacting with the peg rows. A predictor can then describe the average, the variance or the beads distribution after interacting with the $M$ peg rows. In all three cases, this can be described by a probability distribution on $\R$.
\end{itemize}

Let us first consider the case in which we have a predictor $f_m$ that tries to forecast the average position of the bead.
Owing to the formula in \eqref{eq:galton_equation}, we have that the correct mean value is $x_0$, since at each step a bead moves with equal probability to the right or to the left.
In particular, any transformation $\phi_{k,\ell}:\XB\to\XB$ of the form
\[
    \phi_{k,\ell}(x_0,N,M)=(x_0,N+k,M+\ell)
\]
is an invariant transformation for the mean prediction.
On the other hand, we have that changing $x_0$ affects the real value of the mean, in particular any transformation of the form
\[
    T_h:(x_0,N,M) \to (x_0+h,N,M)
\]
is either $\varepsilon$ invariant if $h\le \varepsilon$ or $\delta$-sensitive if $h\ge \delta$ with respect to the Euclidean (or Wasserstein distance since the outcomes are deterministic in this case).
Let us now consider a predictor for the variance $f_\sigma$.
In this case, since the variance of each $X_i$ is $1$ and the interaction at each layer of the Galton board is independent, we have that the variance of \eqref{eq:galton_equation} is equal to $M$.
Therefore, in this case, any transformation of the form
\[
    \phi_{h,k}(x_0,N,M)=(x_0+h,N+k,M)
\]
defines an invariant transformation for the variance, while given $\ell\in\N$ with $\ell\neq 0$
\[
\varphi_{\ell}(x_0,N,M)=(x_0,N,M+\ell)
\]
defines an $\delta$-sensitive transformation with respect to the Euclidean (or Wasserstein distance since the outcomes are deterministic in this case) for every $0<\delta\le1$.
In the previous two cases, we had to forecast for two deterministic quantities (a mean and a variance) hence the most natural choice to compare the prediction would be a suitable euclidean norm.
If we consider a predictor $f$ that forecasts the overall distribution of the beads, the outcome of the experiment cannot be expressed as a real value, but rather via a probability distribution, which depends on all three variables considered $(x_0,N,M)$. 
How the distribution changes depends on what parameter we modify. However, to measure the difference between the two distributions we cannot rely on the classic euclidean norm, but rather on a discrepancy.
The discrepancy choice severely affects the meaning of $\varepsilon$-invariant and $\delta$-sensitive transformation.
Consider for example the Kullback-Leibler discrepancy: if we consider the transformation
\[
    T_h(x_0,N,M)=(x_0+h,N,M)
\]
then $T_h$ represents a $\delta$-sensitive transformation for every $h\neq 0$ since the supports of the two distributions are not nested and hence the Kullback-Leibler discrepancy will take unbounded value.
On the contrary, the same transformation is $\varepsilon$-invariant if $h\le \varepsilon$ and $\delta$-sensitive if $h\ge \delta$ with respect to the Wasserstein distance.

\subsection{A numerical example}
In what follows, we run a simple numerical experiment to empirically validate our argument.
The goal of this experiment is to assess how the distribution of the final positions changes across different Galton boards.
For the sake of completeness, we consider two additional parameters with respect to the ones considered before, that is, the probability of moving left and how much the bead moves left after interacting with a peg row.
Therefore, in total, we have that each Galton board is described by five parameters: the initial position $x_0$, the probability $p$ of moving left, the step size, the number of peg layers $M$, and the number of beads $N$.
We vary one parameter at a time, while keeping the others fixed at the reference values $x_0=0$, $p=0.5$, $\mathrm{step}=1$, $M=1000$ and $N=10^4$.
Since in all the experiments the resulting distributions have different supports, we omit the computation of the Kullback-Leibler, as it would be unbounded.

\begin{table}[t]
\centering

\setlength{\tabcolsep}{3pt}
\begin{tabular}{c@{}}
\includegraphics[width=0.972\linewidth]{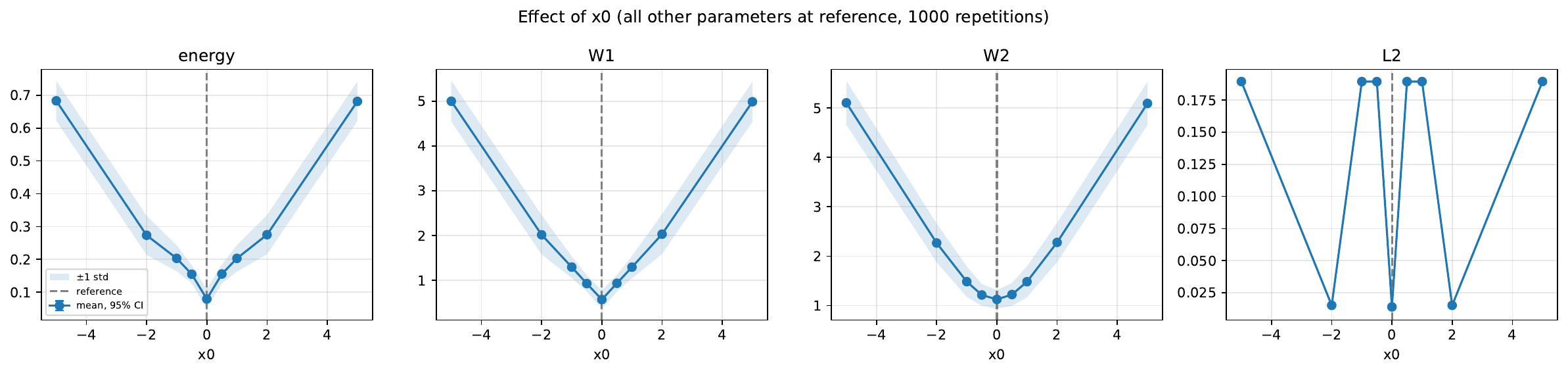}\\
\includegraphics[width=0.972\linewidth]{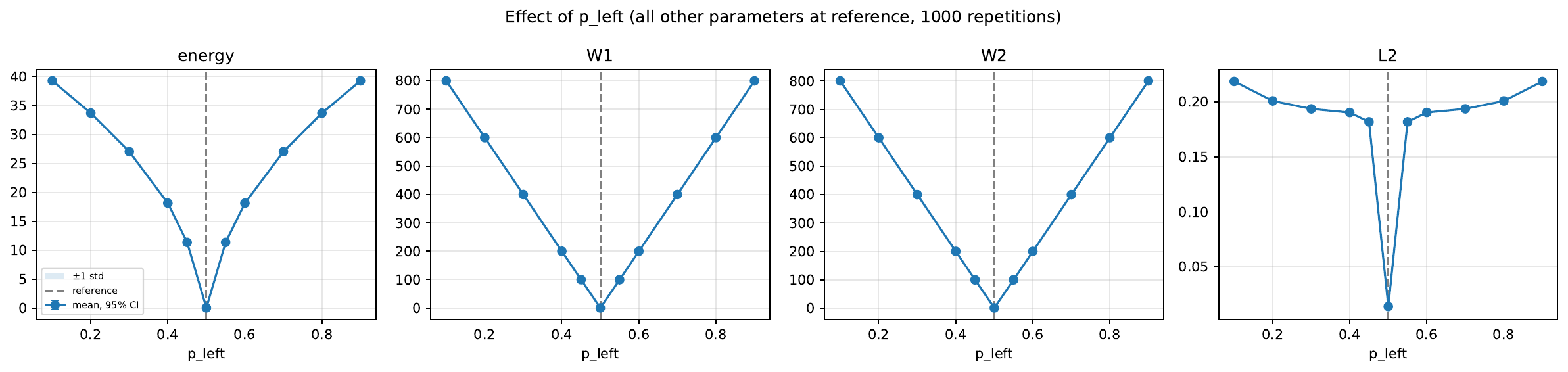}\\
\includegraphics[width=0.972\linewidth]{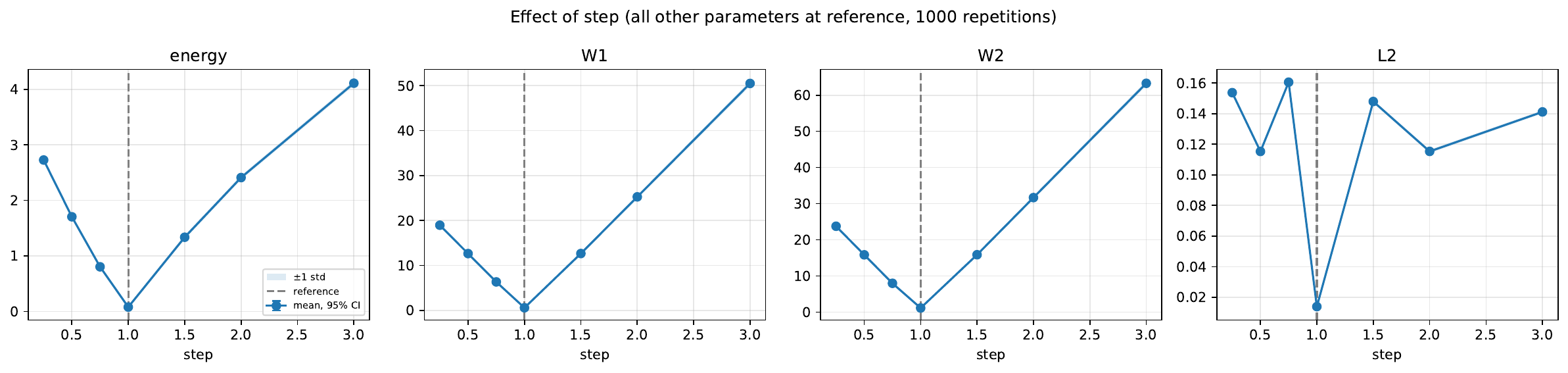}\\
\includegraphics[width=0.972\linewidth]{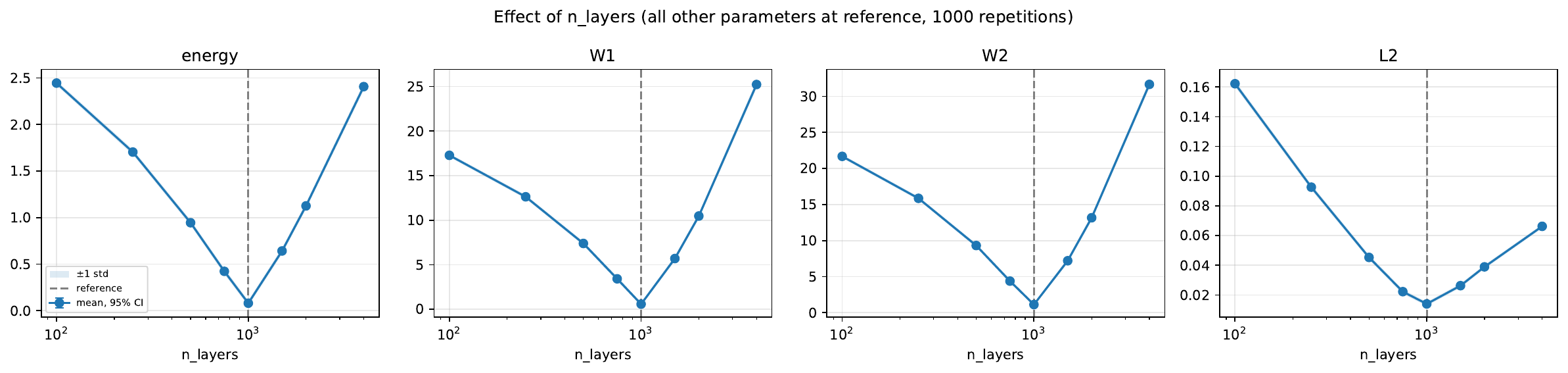}\\
\includegraphics[width=0.972\linewidth]{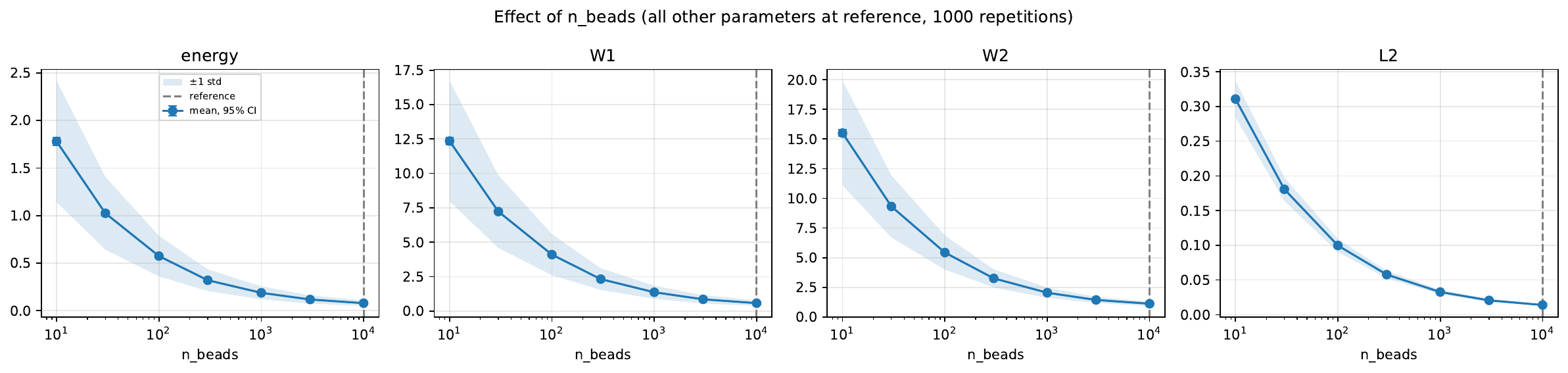}\\
\end{tabular}

\caption{Energy distance, $W_1$, $W_2$ and $L^2$ between the reference Galton board
($x_0=0$, $p=0.5$, step $=1$, $M=1000$, $N=10^4$) and a board in which one parameter
is varied (mean $\pm$ standard deviation over 1000 repetitions).\label{tab:sweeps}}

\end{table}

Table~\ref{tab:sweeps} shows that the square root of the energy distance, $W_1$, and $W_2$ vary smoothly and monotonically with the magnitude of the perturbation. 
Specifically, they increase approximately linearly with $|x_0|$, $|p-0.5|$, and $|\mathrm{step}-1|$, while decreasing towards the noise floor as $M$ increases. 
These properties make them suitable metrics for calibrating the sensitivity and invariance levels of the proposed auditing procedure.
Table~\ref{tab:sweeps} also shows that the $L^2$ distance does not have a good performance. 
Any perturbation that shifts the support away from the reference lattice (e.g., $x_0=\pm0.5,\pm1,\pm5$, or $\mathrm{step}\neq1$) makes the two probability mass functions almost disjoint. 
Consequently, the $L^2$ distance saturates at approximately $0.19$, regardless of the actual magnitude of the distributional change. 
In contrast, lattice-preserving shifts, such as $x_0=\pm2$, yield values close to the noise floor.
A similar pattern emerges when varying $p$: the $L^2$ distance jumps from its noise-floor value at $p=0.5$ to approximately $0.18$ at $p=0.45$, remaining nearly constant up to $p=0.9$.
This contrasts with $W_1$ and $W_2$, which increase steadily over the same range, from approximately $100$ to $800$.

For the sake of completeness, we also apply the same procedure to a Kapteyn board, i.e. a board that replaces the additive displacements of the standard Galton board with multiplicative steps.
At each layer, the displacement of a bead is proportional to its current position, so that the position is rescaled by a constant factor rather than shifted by a fixed amount. 
Starting from $x_0>0$, a bead at layer $t$ moves to
\begin{equation}
    x_{t+1} = x_t \, e^{\pm s},
\end{equation}
where the factor $e^{+s}$ is chosen with probability $1-p$ (right) and $e^{-s}$ with probability $p$ (left), and $s>0$ is the step size as a function of the positive parameter $\delta$.
After $n$ layers, if $K\sim\mathrm{Bin}(n,1-p)$ denotes the number of times the bead moved to the right, its final position will be
\begin{equation}
    x_n = x_0 \, e^{s(2K-n)}.
\end{equation}
The parameter $s$ sets the size of the multiplicative step, i.e.\ each layer rescales the current value by a factor $e^{\pm s}$, while the parameter $p$ is the probability of shrinking the current value (a left move) rather than magnifying it (a right move).
In what follows, we assume that $s=\ln(1+\delta)$ with $\delta>0$.

We run the same experiments for the Galton board.
In particular, the parameters considered are the same with the exception of the step that is no longer additive but multiplicative and thus represented by a $\delta>0$ that describes whether we multiply by $1+\delta$ or divide by $1+\delta$.
Our results are presented in Table \ref{tab:sweeps_k} and confirm the trend observed for the standard Galton board: the $L_2$ metric is the only one that does not behave monotonically with respect to all the parameters as they depart from the fixed baseline, but rather only with respect to the number of beads.
Interestingly, the $L_2$ metric is also the only one that does not correctly identify the asymmetry of the distribution described by the Kapteyn board.
For example, it identifies the output of the Kapteyn board obtained with starting point $x_0=0.75$ as more "different" than those obtained with $x_0=1.5$, $2$, and $3$.
This is counterintuitive, but it is a consequence of the $L_2$ distance being dominated by the height of the densities rather than by how far apart they are: a larger $x_0$ yields a more spread-out final distribution, whose density takes lower values, so its $L_2$ distance from the reference stays small even when the overlap between the two is limited. 
A similar argument could be applied to $\delta$.

Overall, among the metrics considered, $L^2$ appears to be the only one that fails to provide a reliable measure of the magnitude of parameter-induced distributional changes.

\subsection{Learning from the Central Limit Theorem}

The previous experiments showed that not all discrepancies considered in Section \ref{sec:framework} work well while looking at the behaviour of the difference between the original and the modified distribution of beads in the Galton board.  

A meaningful way to understand why this happens, is to take advantage from the deep relationship between Galton board and the Central Limit Theorem, which asserts that if we add together enough independent random variables, the normalized sum looks like a Gaussian bell curve.
Yet for over a century, mathematicians have asked a much sharper question: \emph{how fast} does this happen, and in \emph{what mathematical sense} can we measure the distance to the normal density? Remarkably, three distinct traditions grew up around this question: classical cumulative distribution bounds,  Fourier metrics from kinetic-theory, and  information-theoretic entropy methods.

The classical problem can be formulated as follows.
We take $n$ independent, identically distributed random variables $X_1, \dots, X_n$ with zero mean and unit variance, and form their standardized sum 
\[
S_n = \frac{1}{\sqrt{n}}\sum_{i=1}^n X_i.
\]
How should we measure the gap between the density $h_n$ of $S_n$ and the density $\phi$ of the Gaussian? 

The Classical Berry--Esseen View looks at cumulative distribution functions\footnote{We recall that the cumulative distribution of a density $f$ is defined as $F(t)=\int_{-\infty}^tf(s)ds$.} and measures the worst-case vertical gap between them, namely
$\sup_x |H_n(x) - \Phi(x)|$. Using characteristic functions and clever smoothing inequalities, this approach requires no smoothness on the individual variables (only a finite third moment $\mathbb{E}\left[|X_1|^3\right]$) and delivers the universal $\mathcal{O}(n^{-1/2})$ convergence rate.\cite{bergstrom1949,berry1941,esseen1942,stein1972}
It is clear that these results can be fruitfully connected to discrepancies ensuring weak convergence,  like Wasserstein and/or energy-type discrepancies.

A more recent approach relies on the kinetic-theory view, inspired by gas dynamics and the convergence to Maxwellian equilibrium for the Boltzmann equation.  By weighing the difference of characteristic functions against powers of the frequency $|\xi|$, in Ref. \cite{gabetta1995metrics} it was defined the Fourier distance
    \begin{equation}\label{eq:Fou}
        d_s(h_n, \phi) = \sup_{\xi \neq 0} \frac{|\hat{h}_n(\xi) - \hat{\phi}(\xi)|}{|\xi|^s}, \quad s \ge 2.
     \end{equation}
    In this metric, convergence rates in the Central Limit Theorem become almost effortless to compute: matching moments up to order $k$ immediately yields a rate of $\mathcal{O}(n^{-(s-2)/2})$ for $s \in (2, k+1]$.\cite{gabetta1995metrics,goudon2002} 
    In view of the deep connections between the Fourier--based metric \eqref{eq:Fou} and the Fourier-version of the energy distance,\cite{auricchio2023fourier,auricchio2020equivalence} these results allow one to show that the energy distance is a useful discrepancy to be considered.
    
   Last, the Information-Theoretic (Entropic) View treats the Central Limit Theorem as a statement about the arrow of time and maximum entropy. Since the Gaussian maximizes Shannon differential entropy $-\int h\log h$ among all distributions with a given variance, one can express the Kullback--Leibler discrepancy (relative entropy) as $D(h_n | \phi) = \int h_n \log(h_n / \phi)$.\cite{barron1986}
    Note that, thanks to Pinsker's inequality,\cite{pinsker1964information} bounding relative entropy automatically bounds total variation ($L^1$) distance, which is much stronger than bounding cumulative distribution functions. Under finite fourth moments and mild smoothness, relative entropy decays at the faster rate $\mathcal{O}(1/n)$, which translates to $\mathcal{O}(n^{-1/2})$ in total variation.\cite{artstein2004b,artstein2004a,johnsonbarron2004}
   To be finite, the Kullback--Leibler discrepancy requires the absolute continuity of both densities, and it results useless in the Galton board setting, and in any other setting in which one is interested to evaluate the difference between discrete and continuous distributions.

\begin{table}[t]
\centering

\setlength{\tabcolsep}{3pt}
\begin{tabular}{c@{}}
\includegraphics[width=0.972\linewidth]{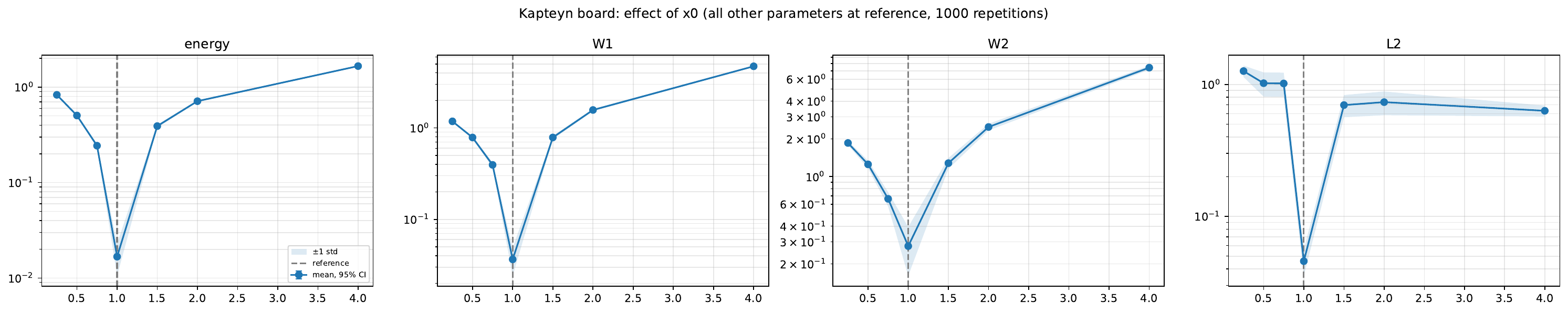}\\
\includegraphics[width=0.972\linewidth]{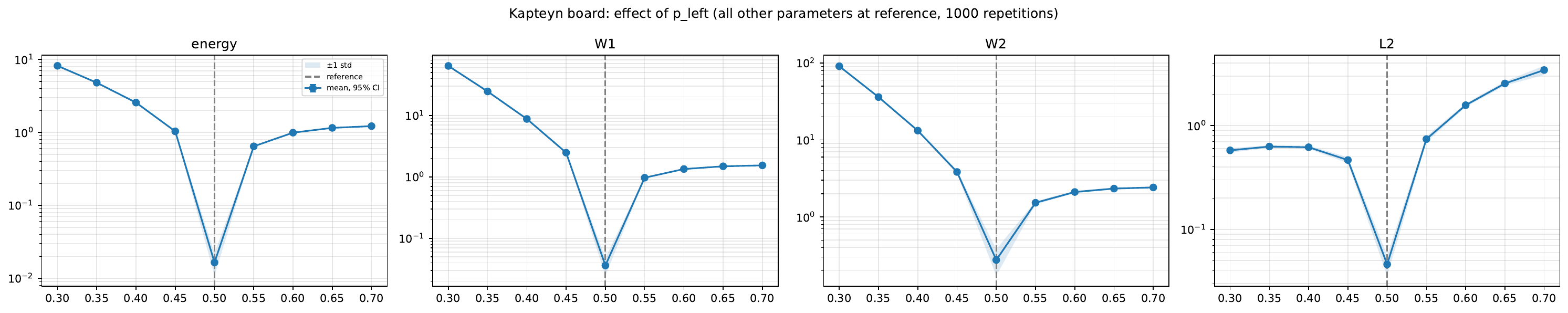}\\
\includegraphics[width=0.972\linewidth]{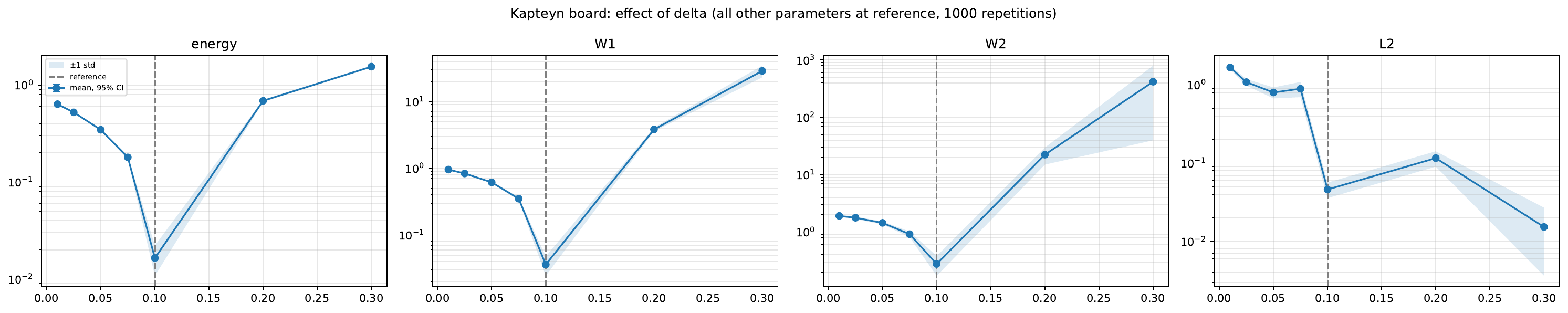}\\
\includegraphics[width=0.972\linewidth]{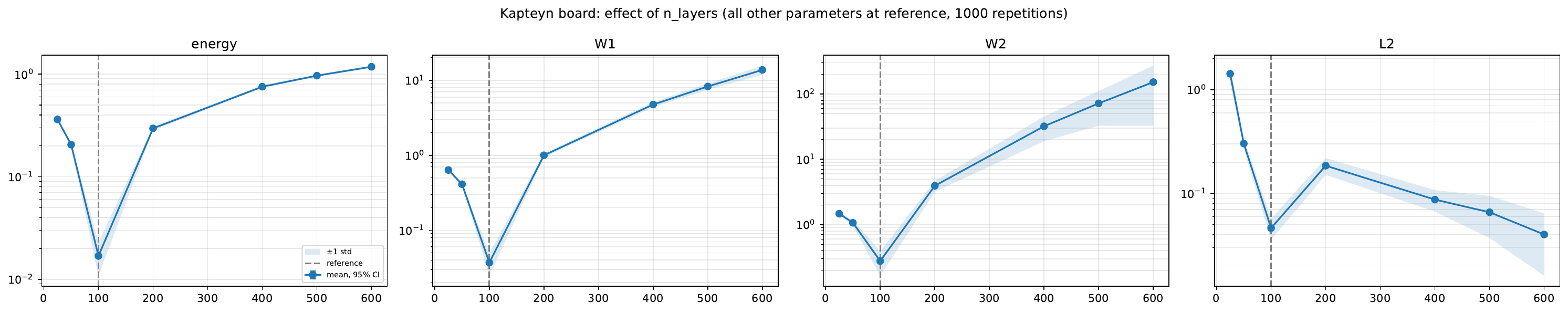}\\
\includegraphics[width=0.972\linewidth]{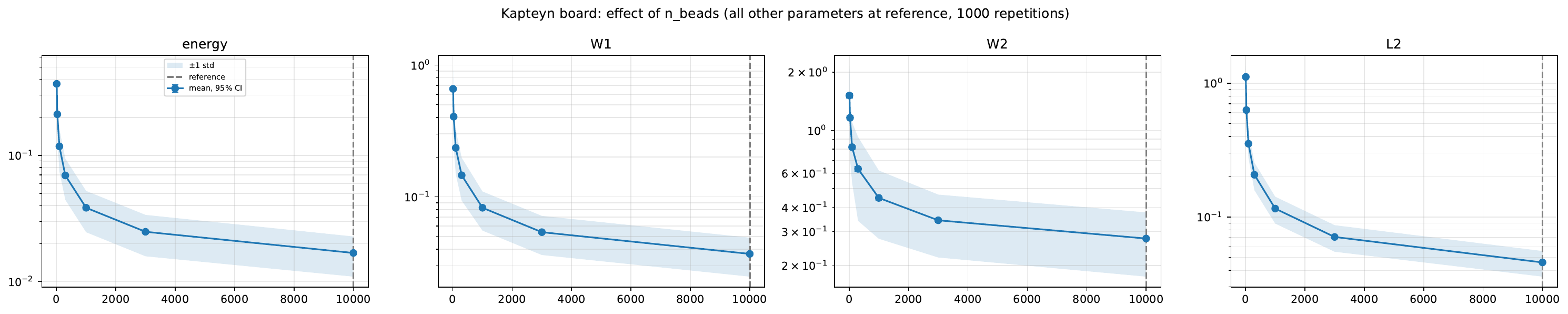}\\
\end{tabular}

\caption{Energy distance, $W_1$, $W_2$ and $L^2$ between the reference Kapteyn board
($x_0=1$, $p=0.5$, step $\delta=0.1$, $M=100$, $N=10^4$) and a board in which one parameter
is varied in logarithmic scale (mean $\pm$ standard deviation over 1000 repetitions).\label{tab:sweeps_k}}

\end{table}

\subsection{A residual neural network inspired by the Galton board}

The Galton Board also offers a different viewpoint into the structure of Neural Networks and on how to build a model capable of preserving meaningful invariances by adopting a structure rather than imposing constraints during the training process.
Recall that a feedforward neural network can be described as a recursive function $\Phi : \R^{N_0} \rightarrow \R^{N_L}$, where $N_k \in \N$ represents the number of neurons in each layer $k = 0, \dots, M$. 
We define $\Phi$ as
\begin{align*}
    \Phi = L_{M} \circ F_{M-1} \circ \dots \circ L_2 \circ F_1 \circ L_1.
\end{align*}
Here, $L_k : \R^{N_{k-1}} \rightarrow \R^{N_k}$ is an affine transformation for $k=1, \dots, M$, defined by
\begin{align*}
    L_k(x) = a_k - B_k x,
\end{align*}
where $a_k \in \R^{N_k}$ is a vector representing the network biases, and $B_k \in \R^{N_{k} \times N_{k-1}}$ is a matrix representing the network weights. The operator $F_{k} : \R^{N_k} \rightarrow \R^{N_k}$ is a nonlinear map given by
\begin{align*}
    F_{k} (\xi) = \left( \sigma (\xi_1), \dots, \sigma (\xi_{N_k}) \right) =: \sigma \left( \xi \right),
\end{align*}    
where $\sigma : \R \rightarrow \R$ is the activation function, typically chosen to be a non-decreasing function.\cite{berner2021modern} 

One of the most remarkable properties of the neural network $\Phi$ is its ability to mimic almost any mathematical relationship, a feature known as its approximation capability. This is guaranteed by a landmark mathematical finding: the Universal Approximation Theorem, first proven by Hornik et al.\cite{hornik1989multilayer} 
In simple terms, the theorem states that a standard multilayer neural network can replicate any continuous function with near-perfect accuracy, as long as the network is given the right weights and biases. 
In essence, this means that given enough neurons, the network $\Phi$ can fit any complex, continuous real-world data pattern as closely as we desire.

Formally, we can express this property as follows: let $f \in C(\R^{N_0})$ be the target continuous function we want to learn, and let $\varepsilon > 0$ represent our maximum allowable error tolerance. If we restrict our focus to a bounded, closed domain (a compact set $K \subset \R^{N_0}$), there will always exist a specific configuration of our network $\Phi$ such that, in the present setting, a certain discrepancy $\Div$ (e.g., $L^p$ norm) between the true function and the network's prediction stays within our prefixed tolerance 
\begin{align*}
   \Div(f,\Phi) \le \varepsilon.
\end{align*}

\subsubsection{From Residual Networks to ODEs}

Residual networks\cite{he2016deep} differ from the standard architecture presented above in two respects: the layer width is constant, i.e., $N_k = N$ for all $k = 0, \dots, M$, and each layer adds a skip connection. Denoting the state of the network at layer $k$ by $z_k \in \R^N$, the forward pass is given by
\begin{align}\label{resi}
    \begin{cases}
    z_{k+1} = z_k + \sigma \left( a_k - B_k z_k \right), \\
    z_0 = x_0,
    \end{cases}
\end{align}
for a given input $x_0 \in \R^N$, where $a_k \in \R^N$ and $B_k \in \R^{N \times N}$. This formulation resembles the explicit Euler scheme for ODEs: introducing an artificial layer step size $\Delta t \ll 1$ and rescaling the activation as $\sigma \to \Delta t\, \sigma$, and interpreting $a_k$, $B_k$ as samples of functions $a(t)$, $B(t)$ at $t_k = k \Delta t$, one formally obtains, as $\Delta t \to 0$, the ODE
\begin{equation*}
    \dot z(t) = \sigma\big( a(t) - B(t) z(t) \big), \qquad z(0) = x_0.
\end{equation*}
Residual networks are known to ease the training of very deep architectures, since the skip connections mitigate the vanishing and exploding gradient problem that often prevents the lower layers from training efficiently.\cite{berner2021modern}

\subsubsection{Stochastic networks with a contraction step}

A classical neural network is a deterministic map: once the parameters are learned, the output is a fixed function of the input. The Galton board suggests a stochastic alternative. At each layer $t$ the state is contracted by a factor $1-\lambda$, $\lambda\in(0,1)$, and perturbed by an i.i.d.\ random bias $\xi_t$:
\begin{equation}\label{eq:recursion}
  X_{t+1} = (1-\lambda)\,X_t + \xi_t, \qquad X_0 = x_0 .
\end{equation}
This is a residual layer as in \eqref{resi} with linear activation, $B_k=\lambda I$ and random bias $a_k=\xi_k$. In the Galton model $\xi_t\in\{-1,1\}$ with $\mathbb P(\xi_t=1)=p$, so that $m:=\mathbb E[\xi_t]=2p-1$ and $\sigma^2:=\operatorname{Var}(\xi_t)=4p(1-p)$. Unrolling \eqref{eq:recursion} gives
\begin{equation}
  X_t = (1-\lambda)^t x_0 + \sum_{k=0}^{t-1} (1-\lambda)^{t-1-k}\,\xi_k,
\end{equation}
hence
\begin{equation}
  \mathbb{E}[X_t] = (1-\lambda)^t x_0 + \frac{m}{\lambda}\bigl(1-(1-\lambda)^t\bigr),
  \qquad
  \operatorname{Var}(X_t) = \sigma^2\,\frac{1-(1-\lambda)^{2t}}{\lambda(2-\lambda)}.
\end{equation}
Thus it is possible to show that $X_t$ converges in law, as $t\to\infty$, to a Gaussian distribution with mean $m/\lambda$ and variance $\sigma^2/(\lambda(2-\lambda))$.

The idea can be extended to other distributions by replacing the linear contraction with a general deterministic map $\varphi_\lambda$ applied along the direct (skip) edge of the network:
\begin{equation}\label{eq:general}
  X_{t+1} = \varphi_\lambda(X_t) + \xi_t, \qquad X_0 = x_0,
\end{equation}
where $(\xi_t)_{t\ge0}$ are i.i.d.\ with a fixed law, independent of $t$. The Galton model is the case $\varphi_\lambda(x)=(1-\lambda)x$ with Bernoulli noise. The Kapteyn construction, which generates skewed (approximately lognormal) laws, is the multiplicative counterpart: $X_{t+1}=X_t^{\,1-\lambda}\,\zeta_t$ with i.i.d.\ $\zeta_t>0$ taking, e.g., two positive values. In the variables $Y_t=\ln X_t$ it reads $Y_{t+1}=(1-\lambda)Y_t+\ln\zeta_t$, i.e., it is of the form \eqref{eq:general} with $\xi_t=\ln\zeta_t$.

In both cases the network is a map that, given $x_0$, returns a sample from a probability distribution. This distribution is ``learned'' in the following sense: after a sufficiently large number $T$ of iterations of \eqref{eq:general}, the law of $X_T$ is close to a target law, provided that $\varphi_\lambda$ and the law of $\xi$ are chosen appropriately; these play the role of the parameters to learn.
We have thus shown that for a Galton-based residual neural network invariance properties can be assessed in a structural manner.

\section{A biological application}
\label{sec:dti_application}

The formulation of Section~2 relates changes in a predictive probability law to transformations of the input. The resulting bounds depend on properties of the conditional law of the phenomenon being modelled. In the Galton-board example of Section~3, this law can be specified, so the effect of a transformation can be studied with reference to the generating process itself. Biological prediction presents a different situation. The conditional law is generally unknown, although established structural information can help identify input changes whose effects are worth examining. We consider this setting in drug--target interaction (DTI) prediction. The aim is to evaluate how trained predictors respond to transformations informed by protein structure, using the observable discrepancies introduced in Section~2, with particular attention to the distinction between transformations expected to be sensitive and invariant.

\subsection{Biological setting and transformations}
\label{sec:dti_setting}

\begin{figure}[tbp]
    \centering
    \includegraphics[width=\linewidth]{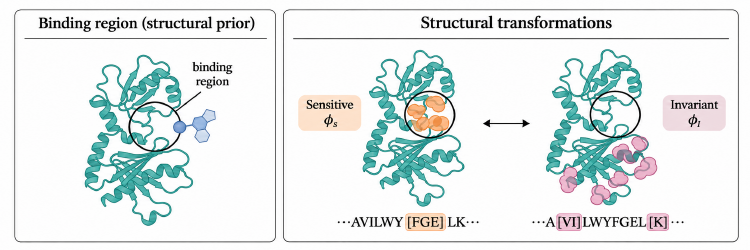}
    \caption{Structural prior and transformations used in
    the drug--target interaction audit.
    The binding region identified by KLIFS defines
    the structural prior $\mathcal P(t)$.
    Sensitive transformations $\phi_{\mathrm S}$
    modify residues selected within this region,
    whereas invariant transformations $\phi_{\mathrm I}$
    act on residues outside it.
    The number of modified residues is matched
    across the two classes.}
    \label{fig:dti_transformations}
\end{figure}

Drug--target interaction (DTI) prediction concerns the binding of a chemical compound, or ligand, to a protein.
Proteins are amino acid chains, whose order defines a sequence and whose three-dimensional arrangement determines which regions are accessible to a ligand. 
One such region is the \emph{binding pocket}, a localized part of the protein in which the ligand can bind. Each amino acid, or \emph{residue}, occupies a position in the sequence.
Residues that form the binding pocket may be far apart along the sequence but close together in the folded protein. 
For protein kinases, the Kinase--Ligand Interaction Fingerprints and Structures (KLIFS) database identifies corresponding binding-pocket residues across different proteins.\cite{kooistra2016klifs,kanev2021klifs} 
These annotations provide a structural basis for selecting which sequence positions to modify in the audit.
For a ligand $d$ and a protein sequence $t$, the model input is $x=(d,t)\in\XB$. 
We take $\YB=\{0,1\}$, where $1$ denotes an interaction.
The biological conditional law $\gamma_{\mid x}$ is unknown, while a trained predictor supplies an interaction probability $p(x)$ and hence a predictive law $f(x)=\operatorname{Bernoulli}(p(x))$. 
We can therefore compare the model's probability laws for an original input and a modified protein sequence without requiring observations of the biological response to that modification.
Writing the protein sequence as $t=(t_1,\ldots,t_M)$, we denote by $\mathcal P(t)\subset\{1,\ldots,M\}$ the positions corresponding to the binding region identified by KLIFS. 
This set is the structural prior used to construct two classes of transformations. 
A \emph{sensitive} transformation $\phi_{\mathrm S}$ modifies positions selected within $\mathcal P(t)$, where changes are expected to affect the interaction. 
An \emph{invariant} transformation $\phi_{\mathrm I}$ modifies positions selected from its complement, providing the structural comparison. 
For the same ligand, the selected supports satisfy
\[
S_{\mathrm S}(t)\subseteq\mathcal P(t),\qquad
S_{\mathrm I}(t)\subseteq\{1,\ldots,M\}\setminus\mathcal P(t),\qquad
|S_{\mathrm S}(t)|=|S_{\mathrm I}(t)|.
\]
The equal number of modified residues allows us to
compare the two classes under a matched intervention
design, as illustrated in
Fig.~\ref{fig:dti_transformations}.
We use masking, in which selected amino acid identities are obscured, and physicochemically constrained substitution, in which selected amino acids are replaced. 
Both operations are applied to each class and their responses are combined in the analysis, so the comparison concerns the structural location of the intervention across two complementary ways of modifying a sequence.
The construction builds on earlier structural audits of DTI predictors~\cite{tarantino2026isaacauditingcausalreasoning}.
The KLIFS annotations thus provide a structural basis for the sensitive and invariant transformations considered in Definitions~\ref{def:invariant} and~\ref{def:sensitive}.
The prior distinguishes regions with different expected
relevance from ligand binding, although the biological
conditional laws required to determine the corresponding
parameters $\varepsilon$ and $\delta$ are not directly
available. The discrepancies between the original and
transformed predictive laws allow us to assess
whether the fitted models exhibit the sensitive--invariant
separation anticipated by the structural prior.

\subsection{Predictive distributions and discrepancies}
\label{sec:dti_protocol}

The analysis uses the Davis kinase benchmark,\cite{davis2011comprehensive} comprising $3,044$ drug--target pairs associated with $208$ proteins for which KLIFS annotations and the corresponding interventions are available. 
We consider three trained predictors that estimate the probability of interaction from information about a drug and a protein.
DeepDTA learns features directly from the protein sequence and a text representation of the drug's chemical structure.\cite{ozturk2018deepdta} 
DeepConvDTI also learns from the protein sequence, but represents the drug by a numerical description of its chemical features.\cite{lee2019deepconv}
TAPB additionally addresses \emph{target prior bias}, the tendency to exploit how frequently a protein is associated with positive interactions in the training data, through a different representation and a debiasing-oriented learning procedure.\cite{lin2025tapb} 
This distinction is relevant to the audit because a predictor may discriminate accurately by exploiting dataset regularities that do not describe the specific molecular interaction.
None of the three models imposes structural constraints requiring their predictions to follow the sensitive--invariant distinction.
The audit is performed on the fitted predictors, with their learned parameters held fixed while the protein input is modified. 
It thus examines the behaviour of a model as it would be used to evaluate new molecular candidates, independently of any retraining or adjustment prompted by the audit itself.
For comparison with standard machine-learning evaluation, we report the area under the receiver operating characteristic curve (AUROC). 
This measures how well a predictor ranks drug--protein pairs with experimentally recorded interactions above pairs recorded as non-interacting in held-out data.
It is a useful measure of discrimination, but does not reveal which molecular information drives a prediction or how the prediction responds to a scientifically meaningful change. 
Such behaviour is consequential when a predicted interaction informs the selection of compounds or the design of subsequent experiments. 
We therefore compare the original and transformed predictive laws using the observable discrepancy of Section~2.4,
\begin{equation}
  \Div\bigl(f(\phi(x)),f(x)\bigr),
  \label{eq:dti_observable}
\end{equation}
with $\phi\in\{\phi_{\mathrm S},\phi_{\mathrm I}\}$. 
This gives a common basis for comparing conventional predictive discrimination with the response prescribed for examination by the structural prior.
The discrepancies of Section~2.1 quantify this response through different properties of probability measures. 
Each drug--target prediction defines a Bernoulli law, so the change induced by a transformation can be expressed in terms of its original and modified interaction probabilities, $p$ and $q$.
With unit distance between the outcomes $0$ and $1$, $W_1=|p-q|$ and $W_2=\sqrt{|p-q|}$. The $L^2$ distance with counting measure and the square-root energy distance both equal $\sqrt{2}\,|p-q|$; we report them together as Energy ($L^2$). 
We also consider Kullback--Leibler (KL) discrepancy, whose value depends on the probabilities before and after transformation, and maximum mean discrepancy (MMD), computed with a Gaussian kernel of bandwidth one.
These measures retain their distinct mathematical definitions and provide a common set of comparisons across the three predictors. 
Their relationships at the level of individual predictions also help interpret the agreement among the discrepancies in the results, where the central question is how each model responds to transformations specified by the structural prior.

The metric discrepancies relate to the
triangular-inequality argument of
Theorem~\ref{thm:simplification_eps_delta}.
KL is included as a complementary discrepancy,
evaluated as $\mathrm{KL}(f(\phi(x))\|f(x))$.

For each fitted predictor, discrepancies are evaluated on the audited pairs under the sensitive and invariant transformations. 
Masking and substitution contribute equally to the summary for each class, and the same intervention design is evaluated for five independently fitted runs. 
Table~\ref{tab:dti_pair} reports the means and standard deviations across their run-level summaries. 
These measurements complement AUROC by describing how the fitted models respond when the protein information selected by the structural prior is changed.

\subsection{Results and discussion}
\label{sec:dti_results}
Table~\ref{tab:dti_pair} places the AUROC values alongside the response to sensitive and invariant transformations. 
DeepDTA has the highest discrimination score ($0.907$), followed by TAPB ($0.882$) and DeepConvDTI ($0.876$). 
The audit asks a different question of these same fitted models. 
Given the structural prior, we expect the predictive law to change more under sensitive transformations than under matched invariant transformations. 
Comparing these discrepancies establishes whether the ordering of the models by predictive discrimination is accompanied by the anticipated structural response.

\begin{table}[h]
\caption{Predictive discrimination and discrepancies under sensitive and invariant transformations defined by the structural prior. AUROC refers to the original audited pairs. Discrepancies are means (standard deviations) across five fitted runs, with equal weight given to masking and substitution. Energy ($L^2$) denotes square-root energy distance, equal here to the $L^2$ distance.}
\label{tab:dti_pair}
\centering
\footnotesize
\setlength{\tabcolsep}{3pt}
\renewcommand{\arraystretch}{1.14}
\begin{adjustbox}{max width=\linewidth}
\begin{tabular}{llcccccc}
\toprule
Model & Class & AUROC & $W_1$ & $W_2$ & KL & Energy ($L^2$) & MMD \\
\midrule
DeepConvDTI & Sensitive & \multirow{2}{*}{0.876} & 0.046 (0.006) & 0.141 (0.011) & 0.035 (0.010) & 0.064 (0.009) & 0.040 (0.006) \\
 & Invariant & & 0.065 (0.002) & 0.173 (0.009) & 0.067 (0.005) & 0.092 (0.003) & 0.058 (0.002) \\
\addlinespace[3pt]
DeepDTA & Sensitive & \multirow{2}{*}{0.907} & 0.059 (0.010) & 0.122 (0.021) & 0.120 (0.024) & 0.084 (0.014) & 0.053 (0.009) \\
 & Invariant & & 0.080 (0.013) & 0.147 (0.026) & 0.202 (0.026) & 0.113 (0.019) & 0.071 (0.012) \\
\addlinespace[3pt]
TAPB & Sensitive & \multirow{2}{*}{0.882} & 0.106 (0.017) & 0.221 (0.025) & 0.184 (0.056) & 0.149 (0.023) & 0.094 (0.015) \\
 & Invariant & & 0.102 (0.016) & 0.216 (0.029) & 0.146 (0.027) & 0.144 (0.022) & 0.091 (0.014) \\
\bottomrule
\end{tabular}
\end{adjustbox}
\end{table}

DeepConvDTI and DeepDTA show the reverse of the expected ordering across all the reported discrepancies.
For Energy ($L^2$), DeepConvDTI has a mean discrepancy of $0.064$ under sensitive transformations and $0.092$ under invariant ones, while DeepDTA gives $0.084$ and $0.113$, respectively. 
The corresponding $W_1$ values are $0.046$ versus $0.065$ for DeepConvDTI and $0.059$ versus $0.080$ for DeepDTA. 
The other measures show the same relative response. In both models, the invariant transformations affect predictions more than the matched sensitive transformations. 
DeepDTA therefore has the strongest discrimination on the observed pairs, while its response to the prescribed transformations runs counter to the structural expectation.
Its strong discrimination on the original dataset does not reveal this feature of its behaviour.
TAPB exhibits a different pattern.
It is the only model for which the sensitive transformations produce a larger mean discrepancy than the invariant transformations throughout Table~\ref{tab:dti_pair}.
The values are $0.106$ and $0.102$ for $W_1$, $0.149$ and $0.144$ for Energy ($L^2$), and $0.184$ and $0.146$ for KL. 
This consistent direction of the sensitive--invariant contrast distinguishes TAPB from both DeepDTA and DeepConvDTI under the same intervention design. 

Across the considered discrepancies, TAPB is therefore
the only predictor whose average responses exhibit
the sensitive--invariant separation anticipated by
the structural prior. This provides an empirical
counterpart, at the level of predictive distributions,
to the distinction expressed through
$\varepsilon<\delta$ in Section~\ref{sec:ppati}.

This observation is particularly relevant to the differences in how the models learn. 
TAPB was developed to reduce dependence on target-related statistical bias, which can support accurate predictions without capturing the specific contribution of a drug--protein pair.\cite{lin2025tapb} 
Its comparatively more favourable structural response is consistent with the rationale for addressing this shortcut. 
Although its training does not enforce a structural response, the different ordering observed for TAPB points to the role that learning strategies can play in how a predictor uses protein information under targeted changes.
The numerical results also clarify the role played by the discrepancies. 
For binary predictive laws, $W_1$, Energy ($L^2$), and MMD are proportional to the same absolute change in interaction probability, and $W_2$ is a monotone transformation of that change. 
Their similar behaviour across models follows from the geometry of the two-point outcome space. 
KL introduces a different weighting through the original and transformed probabilities. 
This difference is visible in TAPB, where the sensitive--invariant contrast is $0.038$ for KL ($0.184$ versus $0.146$), compared with $0.004$ for $W_1$ ($0.106$ versus $0.102$). 
The values are expressed on different scales, but their relative contrasts show how the choice of discrepancy affects the numerical characterization of the same response. 
Importantly, the structural ordering is stable across the measures reported. 
It is reversed for DeepConvDTI and DeepDTA and follows the structural prior for TAPB.
The distinction between predictive performance and structural response matters when scientific models are used beyond benchmark evaluation. 
In drug discovery, predictions can guide the selection of candidate compounds and subsequent experiments, so it is important to understand which changes to a protein sequence affect the model's assessment of an interaction.
The three predictors achieve good discrimination, yet their responses to the same biologically informed transformations differ in a systematic way.
This is particularly relevant for flexible learning architectures, which need not incorporate the physical constraints of molecular binding into their predictions.
TAPB illustrates how a different training strategy can be associated with a more favourable response to the structural prior, even when that prior is not explicitly imposed during training. 
The audit makes these differences measurable after the models have been fitted, providing information about their behaviour that is unavailable from predictive accuracy alone.
Such evidence is valuable when assessing whether a model is suitable for scientific use and for decisions in which the consequences of misleading predictions may be substantial.

\section{Conclusions}
In this paper, we have presented a mathematical framework that can be employed to assess whether artificial intelligence produces outputs that are not only statistically accurate, but also scientifically reliable.
The framework leverages a set of discrepancy functions, along with their properties, to establish conditions under which changing the input to a predictor through meaningful perturbations not used during its training leads to an expected shift in the prediction it returns.
We apply the framework to Galton-board models, for which the probability distribution is known, and to drug-target interaction problems in biology, for which the probability distribution is estimated from the data.
In both cases, we are able to identify which structural changes a neural network model can detect. We thus establish a complementary approach to the evaluation of AI in science. While all discrepancy measures assess whether a model output is statistically correct, only some of them can assess whether the same output is also scientifically relevant.
%
     %
\section*{Acknowledgment}
The work is the result of a joint work between all authors. While G.A. coordinated the theoretical part, B.T. coordinated the empirical part. P.G. and G.T. supervised the work and provided funding.
This work has been written within the activities of GNCS and GNFM groups of INdAM (Italian National Institute of High Mathematics). P.G.  has been funded by the European Union - NextGenerationEU, in the framework of the GRINS- Growing Resilient, INclusive and Sustainable (GRINS PE00000018). 



\bibliographystyle{plain}
\bibliography{biblio}
\end{document}